\documentclass{article}
\IfFileExists{neurips_2025.sty}{\usepackage[final]{neurips_2025}\def\authorbreak{\And}}{
\usepackage[margin=1in]{geometry}
\usepackage{natbib}
\def\authorbreak{\and}
}

\IfFileExists{neurips_2025.sty}{}{\usepackage{lmodern}}
\usepackage[utf8]{inputenc} 
\usepackage{xcolor}
\usepackage[T1]{fontenc}    
\usepackage{hyperref}       
\usepackage{url}            
\usepackage{booktabs}       
\usepackage{amsfonts}       
\usepackage{nicefrac}       
\usepackage{microtype}      
\usepackage{xcolor}         
\usepackage{graphicx}

\usepackage{amsmath}
\usepackage{amssymb}
\usepackage{amsthm}

\hypersetup{
    colorlinks=true,
    linkcolor=[rgb]{0.0,0.0,0.9},
    filecolor=[rgb]{0.0,0.0,0.9},      
    urlcolor=[rgb]{0.0,0.0,0.9},
    citecolor=[rgb]{0.0,0.0,0.9},
    pdftitle={Beyond Least Squares: Uniform Approximation and the Hidden Cost of Misspecification},
    pdfpagemode=FullScreen,
    }

\DeclareMathOperator*{\argmin}{arg\,min}

\newtheorem{defin}{Definition}
\usepackage[capitalize]{cleveref}
\newtheorem{procedure}{Algorithm}

\newtheorem{thm}{Theorem}
\newtheorem{lem}{Lemma}

\newtheorem{prop}[thm]{Proposition}
\newtheorem{ass}{Assumption}
\newtheorem{rem}{Remark}

\crefname{thm}{Theorem}{Theorems}
\crefname{procedure}{Algorithm}{Algorithms}
\crefname{lem}{Lemma}{Lemmas}
\crefname{cor}{Corollary}{Corollaries}
\crefname{prop}{Proposition}{Propositions}
\crefname{rem}{Remark}{Remarks}
\crefname{ass}{Assumption}{Assumptions}
\crefname{exa}{Example}{Examples}

\newcommand{\R}{\mathbb{R}}

\newcommand{\E}{\mathbb{E}}
\newcommand{\Prob}{\mathbb{P}}

\newcommand{\norm}[1]{\|#1\|}

\newcommand{\As}{\mathcal A}

\newcommand{\Es}{\mathcal E}
\newcommand{\Fs}{\mathcal F}
\newcommand{\Gs}{\mathcal G}

\newcommand{\Ss}{\mathcal S}

\newcommand{\Xs}{\mathcal X}

\newcommand{\bm}{\boldsymbol}

\newcommand{\rX}{x}
\newcommand{\rY}{y}
\newcommand{\cX}{\Xs}
\newcommand{\EE}[1]{\mathbb{E}[#1]}
\newcommand{\htheta}{\hat\theta}
\renewcommand{\phi}{\varphi}

\title{Beyond Least Squares: Uniform Approximation and the Hidden Cost of Misspecification}
\author{%
  Davide Maran \\
  Politecnico di Milano\\
  \texttt{davide.maran@polimi.it} \\
  \authorbreak
  Csaba Szepesv\'ari\\
University of Alberta\\
  \texttt{szepesva@ualberta.ca} \\
}
\usepackage{needspace}
\begin{document}
\setlength{\emergencystretch}{2em}

\maketitle

\begin{abstract}
We study uniform prediction error in misspecified linear regression with random design.
The Lebesgue constant of the population projection quantifies the worst-case amplification of the best uniform approximation error. We give finite-sample bounds for ordinary least squares and show how changes in the design distribution affect amplification. A perturbation of relative size inversely proportional to the Lebesgue constant preserves stability up to constants when the proportionality factor is small. Larger changes can cause exponential growth in dimension.
We establish a minimax limitation for scalar ridge in orthonormal coordinates and propose a weighted estimator that preserves the original feature span while using additional features to reduce amplification. Minimizing the empirical Lebesgue constant yields an oracle inequality with an explicit cost for estimating the orthonormal basis. For polynomial regression under uniform sampling, doubling the number of features reduces the population amplification bound from order $\sqrt d$ to a constant. A single continuous target separates the two estimators in the iterated large-sample limit.

\end{abstract}

\section{Introduction}

Value function approximation plays a central role in modern reinforcement learning (RL) and contextual bandit algorithms
\citep{SuBa18,lattimore2020bandit}. 
In many such settings, policies are evaluated or selected based on value estimates obtained by regressing observed returns. To this end, (penalized) linear regression—based on empirical squared loss—serves as a core subroutine due to its simplicity and favorable computational properties~\citep{ernst2005tree,antos2008fitted}.
A fundamental challenge arises, however, when the true value function or reward model lies outside the span of the chosen features—a situation referred to as \emph{model misspecification}. 
Recent work by \cite{du2020good} highlighted that in this setting for any $d$, 
there are feature maps so that
the worst-case prediction error incurred by  least-squares regression can be  \( \sqrt{d} \) larger than the misspecification error,
even if the learner can control the covariate distribution.%
\footnote{\cite{du2020good} prove the stronger result that any learner that has access to a polynomially sized sample must suffer a ``large'' worst-case prediction error no matter the method they use.}
This amplification is concerning because it implies 
that adding more features may not improve the learner's performance  if the misspecification error decreases at a rate of $\Omega(1/\sqrt{d})$.
 As such,  in the RL and bandits communities much ink was spilled on the implications and the control of error amplification \citep{lattimore2020learning,dong2023does,AnNanSz-ICML23,maran2024local,amortila2024mitigating}.

In this paper, we further investigate this error amplification and suggest a method designed to drastically reduce it. We study this problem in the context of \emph{misspecified linear regression} under the \emph{random design setting}, where inputs are drawn from an unknown distribution. 

Our first contribution is to identify how the amplification of the misspecification error depends directly on the interaction between the sampling distribution and the feature subspace. 
Specifically, we show that this amplification is governed by the \emph{Lebesgue constant}—a classical quantity in approximation theory that captures how well the $2$-norm projection underlying least-squares regression projects arbitrary functions onto the span of the features.
For a $G$-optimal population design the usual $\sqrt d$ bound follows from Cauchy--Schwarz. The actual amplification can be much smaller. For arbitrary designs it can also be much larger. We quantify the sensitivity of this phenomenon to changes in the sampling law and give a family where a bounded density ratio coexists with exponential instability.

This sensitivity of least-squares regression to misspecification is in fact a modern re-emergence of a phenomenon that is well known in classical approximation theory.

When polynomial bases are used on equispaced grids, the Runge phenomenon causes the uniform error to explode near the boundary despite good $L^2$ behaviour, precisely because the associated Lebesgue constants grow in an uncontrolled way. 
Likewise, in Fourier approximation, the well-known Gibbs phenomenon, although far milder than the Runge blow-up, causes localized oscillatory overshoots near discontinuities  \citep{GoShu97}.

Under uniform sampling on an interval, the Fourier and polynomial projections have Lebesgue constants of orders $\log d$ and $\sqrt d$, respectively. These rates suggest one possible explanation for the empirical performance of Fourier features in value approximation \citep{konidaris2011value}. The rates describe worst-case errors and need not predict performance on a given target.

Motivated by this connection to the Lebesgue constant, our second contribution is a method for \emph{reducing misspecification error amplification}. 
The approach works by augmenting the original feature set with auxiliary features and then using a weighted ridge regression approach to explicitly regularize the corresponding projection operator to give small error amplification.
We compare our estimator with the best admissible population weights. For polynomial features under uniform sampling we exhibit a stable choice of weights and a continuous target for which ordinary least squares has unbounded error along a subsequence of dimensions.

\section{Problem Formulation}\label{sec:problem}

We consider the problem of estimating a function with \emph{uniform} accuracy using a misspecified linear model.
We first detail the statistical setting, introduce the standing assumptions and define the performance criterion that will be used in the rest of the paper.

Let $\R$ denote the set of reals, $\Xs$ be a measurable input space, and let 
$f: \Xs \to \R$ denote an unknown measurable \emph{target} (or regression)
function that we wish to estimate from a sample 
$D_n = ((\rX_1, \rY_1),\dots,(\rX_n,\rY_n))$ of $n$ independent, identically distributed pairs that belong to $\Xs \times \R$ and which satisfy that
almost surely for all $t\in [n]:=\{1,\dots,n\}$,
\[f(\rX_t) = \E[\rY_t|\rX_t]\,.\]
We denote the marginal distribution of the inputs $\rX_t$ by $\mu$, while the distribution underlying $(\rX_t,\rY_t)$ is denoted by $P$. 

\begin{ass}[Sub–Gaussian Noise]\label{ass:subg}
    For some $\sigma>0$, $\rY_1-f(\rX_1)$ is $\sigma$-subgaussian conditionally on $x_1$. That is, 
    almost surely,
    \[\lambda \in \R\qquad
    \EE{\exp(\lambda(\rY_1-f(\rX_1)))|x_1}\le \exp(\lambda^2 \sigma^2/2)
    \].
\end{ass}

We are interested in the problem of \textit{linear function approximation}. That is, the goal is to
approximate $f$ as a linear combination of $d$ \emph{basis functions}, 
$\phi_1,\dots,\phi_d: \cX \to \R$. 
When these are clear from the context, for $\theta\in \R^d$, we let $f_\theta:\cX \to \R$ be defined via 
\[
f_\theta(x) = \sum_{i=1}^d \theta_i \phi_i(x),\quad x\in \cX\,.
\]
We shall also collect them into a \emph{feature-map} $\bm \phi: \cX \to \R^d$ and write $f_\theta(x) = \bm \phi(x)^\top \theta$, where $\bm \phi(\cdot) = (\phi_1(\cdot),\dots,\phi_d(\cdot))^\top$.
Motivated by the applications mentioned earlier, we depart from the bulk of the literature in this setting and evaluate performance via the uniform (or maximum) norm.
For a function $g:\cX \to \R$, this is defined as 
\(
\|g\|_{\infty} = \sup_{x\in \cX} |g(x)|\,. 
\)
We let $L^\infty(\Xs)$ denote the set of functions with finite maximum norm.
\textbf{In what follows, we assume that both $f$ and our basis functions $\phi_i$ belong to this set.}
For $f\in L^\infty(\Xs)$ and $\theta\in \R^d$ we let
\[
\Es_\infty( \theta,f) := \| f_\theta - f \|_{\infty}\,, 
\qquad 
\Es_\infty(f) :=\inf_{\theta\in \R^d} \Es_\infty(\theta,f).
\]
Thus, $\Es_\infty( \theta,f)$ is the maximum error suffered when approximating $f$ with $f_\theta$.
The quantity $\Es_\infty(f)$ represents the best possible uniform approximation error achievable by our basis functions, and its value is \textit{unknown} to the learner.
When $\Es_\infty(f)>0$, we refer to this as the \emph{misspecified setting}, and refer to $\Es_\infty(f)$ as the \emph{misspecification error}.
In the next section, we investigate the behavior of the error
$\Es_\infty(\htheta_n,f)$ of an ordinary least-squares (OLS) estimate. We select the minimum Euclidean norm solution in case of ties.

\[
\htheta_{n} \in \argmin_{\theta\in \R^d}
\sum_{t=1}^n \left(\rY_t - \bm \phi(\rX_t)^\top \theta\right)^2\,.
\]
As we will see, 
while the OLS estimator is simple, a rigorous analysis of its uniform error under misspecification is involved.

\section{Characterizing the behavior of OLS}\label{sec:char}
\newcommand{\cF}{\mathcal{F}}
\newcommand{\cG}{\mathcal{G}}
\newcommand{\phimag}{\vartheta_{d,2}}
\newcommand{\phimagtwo}{\vartheta^{(n)}_{d,2}}
\newcommand{\Phimag}{\vartheta_{D,2}}
\newcommand{\Phimagtwo}{\vartheta^{(n)}_{D,2}}

Let $\cF = \{ f_\theta\,:\, \theta\in \R^d\}$ denote the subspace of $L^\infty(\Xs)$ spanned by the basis functions underlying the feature-map $\bm \phi$.

\textbf{
From now on we assume that the population Gram matrix $V_\mu = \int \bm{\phi}(x)\bm{\phi}(x)^\top \mu(dx)$ is non-singular.} 
As $n\to \infty$, 
the Strong Law of Large Numbers ensures
that  $f_{\htheta_{n} }$  converges almost surely to 
\begin{equation}
 \Pi_{d,\mu} f := \argmin_{ g\in \cF } \| g - f \|_\mu^2\,, \label{eq:l2projector}
\end{equation}
where $\|\cdot\|_{\mu}$ denotes the $L^2(\mu)$-norm, defined for any measurable $g:\cX \to \R$
by
$\|g\|_\mu^2 = \int_\Xs g^2(x) \mu(dx)$. 
Since  $\mu$ is a probability measure, we have $\|g\|_\mu^2\le \|g\|_{\infty}^2$.
The map  $\Pi_{d,\mu}$ defined in
\cref{eq:l2projector} is the \emph{orthogonal projection} onto $\cF$
with respect to the $L^2(\mu)$ inner product and is well-defined thanks to our assumption on the Gram matrix $V_\mu$.
The map $\Pi_{d,\mu}$ is linear, idempotent and satisfies $\Pi_{d,\mu} f = f$ for all $f\in \cF$.
Moreover, it is non-expansive in the $L^2(\mu)$-norm.

Bounded features thus give, almost surely,
$\lim_{n\to\infty} \Es_\infty(\htheta_{n},f) = \| \Pi_{d,\mu}f - f \|_{\infty}$. 
The first question we must address is how large $\| \Pi_{d,\mu}f - f \|_{\infty}$  can be relative to
the best possible error, $\Es_\infty(f)$.
In other words, by how much is the misspecification error $\Es_\infty(f)$ amplified when
we use the $L^2(\mu)$ projection of $f$ onto $\cF$? The following classical result provides an answer: 

\begin{lem}[Lebesgue's lemma,
e.g., Proposition~4.1 from Chapter 2 of \citet{devore1993constructive}
]
\label{lem:lebesgue} 
Let $\Fs$ be a subspace of a normed space $\Ss$ and let $\Pi:\Ss\to\Ss$ be bounded and linear with $\Pi g=g$ for every $g\in\Fs$.

    Then, for any $f\in \Ss$,
    \[
    \| f - \Pi f \| \le (1+\|\Pi\|) \inf_{g\in \Fs} \| f- g\|\,,
    \]
    where
    $
    \| \Pi\|:= \sup_{f\in \Ss:\ \|f\|\le 1}\|\Pi f\|$
    is the \emph{operator norm} of $\Pi$.
\end{lem}
\Needspace{6\baselineskip}
\begin{proof}
Fix any $g\in\Fs$. Since $\Pi g=g$, linearity gives
\[
 f-\Pi f=(f-g)-\Pi(f-g).
\]
The triangle inequality and the definition of the operator norm now yield
\[
 \|f-\Pi f\|\le \|f-g\|+\|\Pi(f-g)\|
 \le (1+\|\Pi\|)\|f-g\|.
\]
Taking the infimum over $g$ proves the claim.
\end{proof}

Applying this result to our setting with $(\Ss,\norm{\cdot})=(L^\infty(\Xs),\norm{\cdot}_\infty)$
we obtain
\[
\| f - \Pi f \|_{\infty} \le (1+\|\Pi\|_{\infty}) \inf_{g\in \Fs} \| f- g\|_{\infty},
\]
where  $\|\Pi\|_{\infty}$ denotes the operator norm $\|\Pi\|_{L^\infty(\Xs)\to L^\infty(\Xs)}$.
In honor of its discoverer, this quantity is formally named as follows:

\begin{defin}[Lebesgue constant]\label{def:leb}
    For a linear operator $\Pi: L^\infty(\Xs) \to L^\infty(\Xs) $, its induced norm is called the \emph{Lebesgue constant} associated with $\Pi$, and is denoted by
    \[
    \Lambda(\Pi):=\|\Pi\|_{\infty} = \sup_{f\in L^\infty(\Xs):\norm{f}_\infty\le 1} \| \Pi f \|_{\infty}\,.
    \]
\end{defin}

Since the Lebesgue constant of our projection operators will be frequently needed,
 to minimize clutter we introduce the shorthand 
\begin{align*}
    \Lambda_{d,\mu} :=  \Lambda(\Pi_{d,\mu}).
\end{align*}

The subspace $\Fs$ alone determines the intrinsic misspecification error $\Es_\infty(f)$, while its interplay with $\mu$ governs the projection $\Pi_{d,\mu}$ and the amplification factor $\Lambda_{d,\mu}$.
With the notation just introduced,  \cref{lem:lebesgue} yields the upper bound 
\begin{align}
\| f - \Pi_{d,\mu} f \|_{\infty} \le (1+\Lambda_{d,\mu}) \Es_\infty(f)\,. \label{eq:lebbound}
\end{align}

It is easy to see that $\Lambda_{d,\mu}\ge 1$ (consider any nonzero $f\in \cF$). 
Unfortunately, there is no general upper limit on how large this constant can be.
Moreover, the bound in \cref{lem:lebesgue} is essentially tight:
\begin{thm}\label{thm:lowerboundone}
If $\Fs$ is proper in $L^\infty(\Xs)$, then
\[
\Lambda_{d,\mu}-1\le
\sup_{f\notin\Fs}\frac{\|f-\Pi_{d,\mu}f\|_\infty}{\Es_\infty(f)}
\le 1+\Lambda_{d,\mu}.
\]
\end{thm}
\Needspace{6\baselineskip}
\begin{proof}
The upper bound follows from \cref{eq:lebbound}. For the converse, the zero function is an admissible approximant, so $\Es_\infty(f)\le\|f\|_\infty$. Moreover, $\Fs$ is closed by finite dimensionality. Thus the denominator is positive whenever $f\notin\Fs$.

Writing $P=\Pi_{d,\mu}$, we obtain
\[
 \sup_{f\notin\Fs}\frac{\|(I-P)f\|_\infty}{\Es_\infty(f)}
 \ge \sup_{f\notin\Fs}\frac{\|(I-P)f\|_\infty}{\|f\|_\infty}
 =\|I-P\|_\infty
 \ge \|P\|_\infty-1.
\]
The equality holds because $I-P$ vanishes on $\Fs$. The last step is the reverse triangle inequality.
\end{proof}

To state the result,
we need one additional quantity characterizing the feature space. 
Let $(\overline\phi_i)_{1\le i \le d}$ be an orthonormal basis of $\cF$ with respect to $L^2(\mu)$ (obtained, for instance, via the Gram-Schmidt procedure on the original basis functions). 
We let $\overline{\bm \phi}: \Xs \to \R^d$ 
denote the orthogonalized featuremap defined via
$\overline{\bm \phi}(x) = (\overline\phi_1(x),\dots,\overline\phi_d(x))^\top$.
We further define 
$\phimag = \sup_{x\in \cX} \| \overline{\bm \phi}(x) \|_2$.

While the orthonormal basis $(\overline\phi_i)_{1\le i \le d}$ is not unique, the quantity
$\phimag$ is \emph{uniquely defined}. In particular (see \cref{prop:twoinfinity}), it is the $L^2(\mu)\to L^{\infty}(\Xs)$ operator norm of the projection $\Pi_{d,\mu}$:
\begin{equation}
    \phimag= \|\Pi_{d,\mu}\|_{L^2(\mu)\to L^\infty(\cX)}\label{eq:twoinf}.
\end{equation}
Being $\mu$ a probability measure, $\Lambda_{d,\mu}= \|\Pi_{d,\mu}\|_{L^\infty(\cX)\to L^\infty(\cX)}\le \|\Pi_{d,\mu}\|_{L^2(\mu)\to L^\infty(\cX)}=\phimag$.
\begin{thm}\label{thm:reg}
Assume \cref{ass:subg} and finite $\Xs$. Write $L=\phimag$, $B=(1+\Lambda_{d,\mu})\Es_\infty(f)$,
$t=\log(8d|\Xs|/\delta)$, $0<\delta<1$.
For $n\ge 64L^2t$, with probability at least $1-\delta$,
\[
\Es_\infty(\htheta_n,f)\le B+
C_0\left[(\sigma+B)L\sqrt{t/n}
+B L^2\sqrt d\,t/n\right]
\]
for a universal constant $C_0$.
\end{thm}
The leading random-design term depends on the residual size $B$. For fixed features the last term is of smaller order. In contrast, conditioning on the design gives the following guarantee with no separate term for fluctuations of the residual.

\paragraph{A uniform, semi-empirical bound}
Our purpose here is to bound the uniform error of the OLS estimate using empirical quantities.
Let $\mu_n = \frac1n \sum_{t=1}^n \delta_{x_t}$ denote  the empirical measure associated with the inputs $(x_1,\dots,x_n)$. 
A key advantage of this analysis is that it relies on the empirical Lebesgue constant
$\Lambda_{d,\mu_n}$ associated with $\Pi_{d,\mu_n}$, allowing us to drop all assumptions regarding how the inputs are generated (i.e., it applies to fixed design).
The empirical operator
 $\Pi_{d,\mu_n}$ takes the form
\[
\Pi_{d,\mu_n} f(\cdot):=\bm \phi_d(\cdot)^\top(\Phi^{\top}\Phi)^{-1}\Phi^{\top}\text{\textbf f}_n\qquad 
\text{where} \qquad \text{\textbf f}_n :=[f(x_1),\dots, f(x_n)]^\top,
\]
and $\Phi\in \R^{n\times d}$ is the design matrix with rows $\bm \phi^\top(x_t)$. 
Analogous to the population case, assuming that $V_{\mu_n}$ \textbf{is non-singular}, we let  $(\widehat\phi_i)_{1\le i \le d}$ be an orthonormal basis of $\cF$ in $L^2(\mu_n)$, define the feature map $\widehat{\bm \phi}: \Xs \to \R^{d}$ via
 $\widehat{\bm \phi}(x) = (\widehat\phi_1(x),\dots,\widehat\phi_d(x))^\top$, and let $\phimagtwo = \sup_{x\in \cX} \| \widehat{\bm \phi}(x)\|_2$.
\begin{thm}\label{thm:reg2}
For any fixed full-rank design on finite $\Xs$, assume independent centered conditionally $\sigma$-sub-Gaussian errors given the inputs. For $0<\delta<1$, with conditional probability at least $1-\delta$,
\[
\Es_\infty(\htheta_n,f)\le (1+\Lambda_{d,\mu_n})\Es_\infty(f)
+\sigma\phimagtwo\sqrt{2\log(2|\Xs|/\delta)/n}.
\]
\end{thm}
Since $\Lambda_{d,\mu_n}\le\phimagtwo$, this recovers the usual order of the bound of \citet{lattimore2020learning} whenever $\phimagtwo=O(\sqrt d)$. For partition indicators with all cells sampled the empirical projection averages within cells, so its Lebesgue constant is exactly one. The identity $\int\|\overline{\bm\phi}\|_2^2\,d\mu=d$ always gives $\phimag\ge\sqrt d$.

\subsection{The Lebesgue constant: properties and particular cases}\label{sec:leb}
\begin{table}[t]\centering
\caption{Examples on $[-1,1]$. Polynomial interpolation uses $d$ equally spaced nodes. The Fourier and wavelet entries refer to complete frequency bands and complete resolution levels, respectively.}\label{tab:exleb}
\begin{tabular}{@{}llll@{}}\toprule
Features & Design & $\Lambda_{d,\mu}$ & Reference\\\midrule
Polynomials & Equal grid & Exponential & \citet{quarteroni2010numerical}\\
Polynomials & Uniform & $\Theta(\sqrt d)$ & \cref{thm:paper}\\
Fourier & Uniform & $O(\log d)$ & \citet{katznelson2004introduction}\\
Fixed-order B-splines & Uniform & $O(1)$ & \citet{huang2003local}\\
Localized wavelets & Uniform & $O(1)$ & \citet{chen2013optimal}\\\bottomrule
\end{tabular}
\end{table}
\Cref{tab:exleb} illustrates the range of possible behaviors. To use such bounds under a different design, we need to understand how its density affects the projection.
\begin{prop}[Stability under a change of measure]\label[prop]{prop:densityratio}
Let $0<c\le w=d\mu/d\nu\le C<\infty$ almost everywhere. Set $\eta=(C-c)/(C+c)$, $\Lambda=\Lambda_{d,\nu}$ and $L=\vartheta_{d,2}(\nu)$, the quantity in \eqref{eq:twoinf} under $\nu$. Then
\[
\Lambda_{d,\mu}\le \Lambda+\frac{C-c}{2\sqrt{cC}}L.
\qquad
\text{If }\eta\Lambda<1,\quad
\Lambda_{d,\mu}\le\frac{(1+\eta)\Lambda}{1-\eta\Lambda}.
\]
\end{prop}
For instance, $\eta\Lambda\le1/2$ ensures $\Lambda_{d,\mu}\le4\Lambda$. The dependence of this sufficient condition on $\Lambda$ is essential in the worst case.
\begin{thm}[Instability under a change of measure]\label{thm:shift}
For every $0<\eta<1$ and $d\ge3$, there are $d$ features on $2(d-1)$ points and two full-support laws with
\[
\left\|\frac{d\mu}{d\nu}-1\right\|_\infty=\eta,\qquad
\Lambda_{d,\nu}\le 4/\eta,\qquad
\Lambda_{d,\mu}\ge (1-\eta)2^{d-2}.
\]
\end{thm}
Thus a fixed density ratio alone cannot transfer a dimension-free bound between arbitrary designs. The construction allows the feature space and the laws to vary with dimension.

\section{Regularized estimators}\label{sec:improved}
Consider scalar ridge in population-orthonormal coordinates, with penalty $\lambda\|\theta\|_2^2$ added to the mean squared loss. The population solution is
\begin{equation}\label{eq:ridge}
P^\lambda f=(1+\lambda)^{-1}\Pi_{d,\mu}f.
\end{equation}
Indeed the normal matrix is $(1+\lambda)I$. The empirical solution in the same coordinates converges almost surely to this operator for each fixed $\lambda$ by the strong law.
\begin{thm}[Scalar ridge]\label{thm:lowridge}
Let $0<\epsilon\le1$, $\Lambda=\Lambda_{d,\mu}$,
$\Gs_\epsilon=\{f:\|f\|_\infty\le1,\ \Es_\infty(f)\le\epsilon\}$ and
$R_\epsilon(\lambda)=\sup_{f\in\Gs_\epsilon}\|f-P^\lambda f\|_\infty$.
For every $\lambda\ge0$,
\[
R_\epsilon(\lambda)\ge
\max\left\{\frac{\lambda}{1+\lambda},
\epsilon\left(\frac{\Lambda}{1+\lambda}-1\right)\right\}.
\]
For $\Lambda\ge2$ this gives
$\inf_{\lambda\ge0}R_\epsilon(\lambda)\asymp\min\{1,\epsilon\Lambda\}$
with absolute constants.
\end{thm}
The penalty here is chosen before the target. Shrinking all coordinates together incurs bias even for exactly representable targets. This motivates keeping the first $d$ coordinates fixed.

\paragraph{Stabilization via Feature Augmentation} 
Let us denote our original feature map by $\bm{\phi}_d$ and its corresponding subspace by $\Fs_d$.
We now augment this map with $D-d$ additional features, yielding the extended map
$\bm \phi_D$. 
While these extra features could be arbitrary, many standard bases (Fourier, polynomials, splines) have a natural nested structure that provides a canonical sequence of extensions. 

Let $\bm{\overline{\phi}}_D$ denote the orthonormal basis for this extended space obtained via Gram-Schmidt on $\bm{\phi}_D$ with respect to $L^2(\mu)$.
We now define a weighted ridge regression operator on this extended basis. 
For any sequence of weights $\bm{\lambda} = (\lambda_1, \dots, \lambda_D) \in [0,\infty)^D$, let
\begin{equation}
    \Pi_{\bm \alpha, \mu}^{\text{Ridge}}f(x):=\sum_{i=1}^D  \alpha_i{\overline \phi}_i(x)\int_\Xs {\overline \phi}_i(z)f(z)\ d\mu(z) \qquad \text{where }\qquad \alpha_i=\frac{1}{1+\lambda_i}\label{eq:attenuation_op}.
\end{equation}
Crucially, we want this new operator to serve as a superior replacement for $\Pi_{d,\mu}$ 
while maintaining the approximation power of our original space $\mathcal{F}_d$.
We do not aim to target the potentially better (but likely much less stable) approximation of the full space $\Fs_D$.
This requirement forces us to use \textit{zero} regularization on the first $d$ components ($\lambda_i=0 \implies \alpha_i=1$ for $i \le d$), 
ensuring that every function in $\mathcal{F}_d$ is fixed by the operator.
This leads to the set of valid \textit{attenuation parameters}:
\begin{equation}
    \As_d^D:=\{\bm \alpha \in [0,1]^D: \forall i\le d,\ \alpha_i=1\}\,.\label{eq:attenuation}
\end{equation}
For any $\bm{\alpha} \in \mathcal{A}_d^D$, the operator $\Pi_{\bm{\alpha}, \mu}^{\text{Ridge}}$ fixes every function in $\Fs_d$, thereby avoiding the pitfall of standard ridge regression.
We assume a nonsingular population Gram matrix in dimension $D$ and use ordered Gram--Schmidt with positive diagonal throughout. We allow $\alpha_i=0$ by constraining the corresponding coefficient to zero, the limit of an infinite penalty. The operator may take values outside $\Fs_d$ and need not be idempotent.

\begin{rem}[Connection to Averaging Projections] 
This formulation generalizes the classical technique of averaging projections to increase stability. For instance, the averaged operator $\bar{\Pi} = \frac{1}{D-d+1}\sum_{k=d}^D \Pi_{k,\mu}$ is exactly equivalent to \cref{eq:attenuation_op} with a specific choice of linearly decaying weights $\bm{\alpha} \in \mathcal{A}_d^D$. The intuition is that while individual high-degree projections $\Pi_{k,\mu}$ may oscillate wildly, these oscillations often cancel out when averaged, leaving a stable estimate. 
Our framework allows for optimizing these weights directly.
\end{rem}
\subsection{Weighted ridge estimator and the Oracle Operator}\label{sec:weighted}

Every operator $\Pi_{\bm \alpha, \mu}^{\text{Ridge}}$ with  $\bm \alpha \in \As_d^D$ maintains
the elements of the original subspace $\Fs_d$ as its fixed points. 
Hence, the operators satisfy the conditions of Lebesgue's Lemma (\cref{lem:lebesgue}) with $\cF = \cF_d$. 
Denoting by  $\Lambda_{\bm \alpha, \mu}$ the Lebesgue constant of $\Pi_{\bm \alpha, \mu}^{\text{Ridge}}$,
we immediately obtain the following result:

\begin{prop}\label[prop]{leb:one}
    Let $\bm \alpha \in \As_d^D$ (see \eqref{eq:attenuation}) and $\Pi_{\bm \alpha, \mu}^{\text{Ridge}}$ be defined as in \eqref{eq:attenuation_op}. Then, for any $f\in L^\infty(\cX)$,
    \[
    \|f-\Pi_{\bm \alpha, \mu}^{\text{Ridge}}f\|_\infty
    \le 
    (1+ \Lambda_{\bm \alpha, \mu})\Es_\infty(f)\,.
    \]
\end{prop}

Having established in \cref{leb:one} that the error amplification is governed by $\Lambda_{\bm{\alpha}, \mu}$, our goal is to select the parameter $\bm{\alpha} \in \mathcal{A}_d^D$ that minimizes this constant. We refer to this ideal choice as the \emph{Oracle choice}:
\[
\bm \alpha_{\mu}^{\text{Oracle}}\in\argmin_{\bm \alpha \in \As_d^D} \Lambda_{\bm \alpha, \mu}\,,
\qquad  
\Lambda_{\mu}^{\text{Oracle}}:=\min_{\bm \alpha \in \As_d^D} \Lambda_{\bm \alpha, \mu}.
\]

Unfortunately, $\bm \alpha_{\mu}^{\text{Oracle}}$ is unknown to the learner, as it depends on the unknown distribution $\mu$.
The remainder of this section addresses two key questions:
\begin{itemize}
    \item \textbf{Q1} Can we design a finite sample estimator whose error, for fixed $\bm \alpha\in \As_d^D$, asymptotically scales with $\Lambda_{\bm \alpha, \mu}$?
    \item \textbf{Q2} Can we design a finite sample estimator whose error asymptotically scales 
    with the optimal $\Lambda_{\mu}^{\text{Oracle}}$?
\end{itemize}

\paragraph{Q1} To answer these questions, we first  generalize \cref{thm:reg2} to
incorporate regularization with a chosen parameter $\bm \alpha$.
Although $\mu$ is unknown, we can define an empirical counterpart of the operator  in \cref{eq:attenuation_op} using the empirical measure $\mu_n$. 
Recalling that $\bm {\widehat \phi}_D$ is the feature map obtained by orthogonalizing $\bm {\phi}_D$ w.r.t.  $\mu_n$, we have

\begin{align}
        \Pi_{\bm \alpha, \mu_n}^{\text{Ridge}}f(\cdot)&:=\sum_{i=1}^D  \alpha_i{\widehat \phi}_i(\cdot)\frac{1}{n} \sum_{t=1}^n{\widehat \phi}_i(x_t)f(x_t).\label{eq:emp_proj}
\end{align}

This empirical operator has two key properties: (1) it depends on the evaluations $f(x_t)$, and  (2) 
its output is a linear combination of the basis functions ${\widehat \phi}_i$. 
Property (1) allows us to estimate $\Pi_{\bm \alpha, \mu_n}^{\text{Ridge}}f(\cdot)$ from noisy data
by simply replacing the unknown values
$f(x_t)$ with the observed targets $y_t$. 
Property (2) ensures that the resulting estimate can be parameterized as $\bm \phi_D(\cdot)^\top\htheta$
for some coefficient vector $\htheta$.
Specifically, let
$R_n$ be the upper triangular matrix 
from the Gram-Schmidt procedure, such that
$\bm \phi_D(\cdot)^\top=\bm {\widehat \phi}_D(\cdot)^\top R_n$.
Letting $I_\alpha=\text{diag}(\bm \alpha)$ be the regularization weight matrix, we define our estimator as follows:
\begin{equation}\htheta_{n,\bm \alpha}:=R_n^{-1}I_{\bm \alpha}\frac{1}{n} \sum_{t=1}^n\bm {\widehat \phi}_D(x_t)y_t.\label{eq:finalest}\end{equation}
Write $\widehat f_{\bm\alpha}=\bm\phi_D^\top\htheta_{n,\bm\alpha}$ and $\widehat L=\Phimagtwo$, the empirical analogue of $L=\Phimag$ in dimension $D$. On rank failure define the output to be zero. Throughout, $\Es_\infty(f)$ still refers to the base space $\Fs_d$. For $0<\delta<1$ put
\[
b_D(\delta)=
\begin{cases}
\sqrt{2\log(2|\Xs|/\delta)},&|\Xs|<\infty,\\
2\sqrt{2\log(2\cdot5^D/\delta)},&\text{otherwise}.
\end{cases}
\]
\begin{thm}\label{thm:opkill}
Under the conditional noise assumptions of \cref{thm:reg2}, for any full-rank design and any admissible weights chosen using the inputs alone, with conditional probability at least $1-\delta$,
\[
\|f-\widehat f_{\bm\alpha}\|_\infty\le
(1+\Lambda_{\bm\alpha,\mu_n})\Es_\infty(f)
+\sigma\widehat L b_D(\delta)/\sqrt n.
\]
\end{thm}
To compare with a population oracle we must account for the change of orthonormal basis as well as the empirical integration error.
\begin{prop}\label[prop]{prop:empleb}
For i.i.d.\ inputs let $t=\log(8D/\delta)$ and $n\ge64L^2t$. With probability at least $1-\delta$, the empirical Gram matrix is nonsingular, $\widehat L\le\sqrt2 L$, and
\[
|\widehat L-L|+
\sup_{\bm\alpha\in\As_d^D}
|\Lambda_{\bm\alpha,\mu_n}-\Lambda_{\bm\alpha,\mu}|
\le \Delta_n(\delta):=C_1 L^2\log(2D)\sqrt{t/n},
\]
where $C_1$ is universal.
\end{prop}
\paragraph{Q2. Choosing weights.}
For a full-rank design, write $u=\widehat{\bm\phi}_D$ and
\[
J(\bm\alpha)=\Lambda_{\bm\alpha,\mu_n}
=\sup_{x\in\Xs}\frac1n\sum_{t=1}^n
|u(x)^\top I_{\bm\alpha}u(x_t)|.
\]
\begin{prop}\label[prop]{prop:convex}
$J$ is convex and $\widehat L$-Lipschitz in Euclidean norm.
\end{prop}
\begin{thm}\label{thm:convergencegrad}
For $D>d$, given exact subgradients of the ambient objective, \cref{alg:subg} returns feasible weights $\widehat{\bm\alpha}$ with
$J(\widehat{\bm\alpha})-\min J\le\widehat L\sqrt{(D-d)/I}$ after $I\ge1$ iterations. For $D=d$ use the unique feasible vector.
\end{thm}
For finite $\Xs$ the inner maximization is a finite search. On a general domain the iteration bound presumes access to a subgradient oracle. We call the resulting estimator the Best Weighted Regularizer (BWR),
\begin{equation}\label{eq:BWR}
\htheta_{n,\mathrm{BWR}}=\htheta_{n,\widehat{\bm\alpha}},
\qquad \widehat f_{\mathrm{BWR}}=\bm\phi_D^\top\htheta_{n,\mathrm{BWR}}.
\end{equation}
\begin{thm}[Oracle inequality]\label{thm:BWRfinal}
Under \cref{ass:subg}, let $0<\delta<1$, $n\ge64 L^2\log(16D/\delta)$. Choose measurable input-only weights with empirical suboptimality at most $\tau\ge0$ on full-rank designs. With probability at least $1-\delta$,
\[
\|f-\widehat f_{\mathrm{BWR}}\|_\infty
\le (1+\Lambda_\mu^{\mathrm{Oracle}}+\tau+\Delta_n(\delta/2))\Es_\infty(f)
+\frac{\sqrt2\,\sigma L b_D(\delta/2)}{\sqrt n}.
\]
\end{thm}
Only the misspecification term pays for estimating the Lebesgue constant. The example in \cref{sec:sharp} shows why a quadratic dependence on $L$ can arise even in fixed dimension. For $\tau>0$, \cref{thm:convergencegrad} suffices with $I\ge\widehat L^2(D-d)/\tau^2$ and at least one iteration.

\section{Case study: polynomial basis \label{sec:poly}}
\IfFileExists{images/plot_est_d=20.pdf}{\IfFileExists{images/plot_est_d=30.pdf}{

\begin{figure}[t]
  \centering

  \begin{minipage}[t]{0.8\textwidth}
    \centering
    \includegraphics[width=\linewidth]{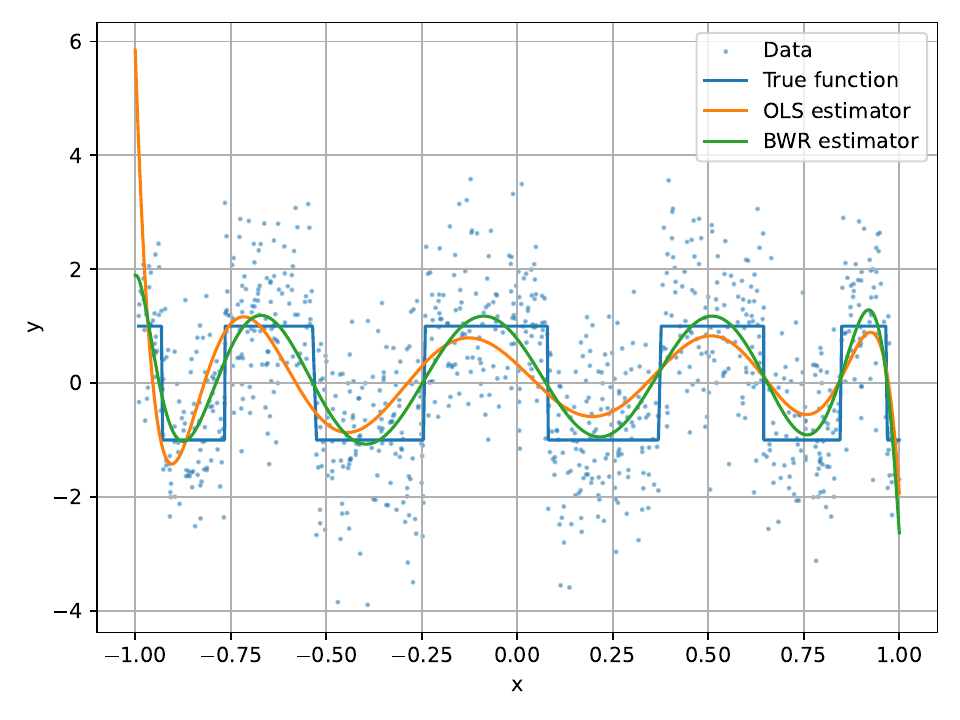}

    \label{fig:imageA}
  \end{minipage}
  \hfill         

  \begin{minipage}[t]{0.8\textwidth}
    \centering
    \includegraphics[width=\linewidth]{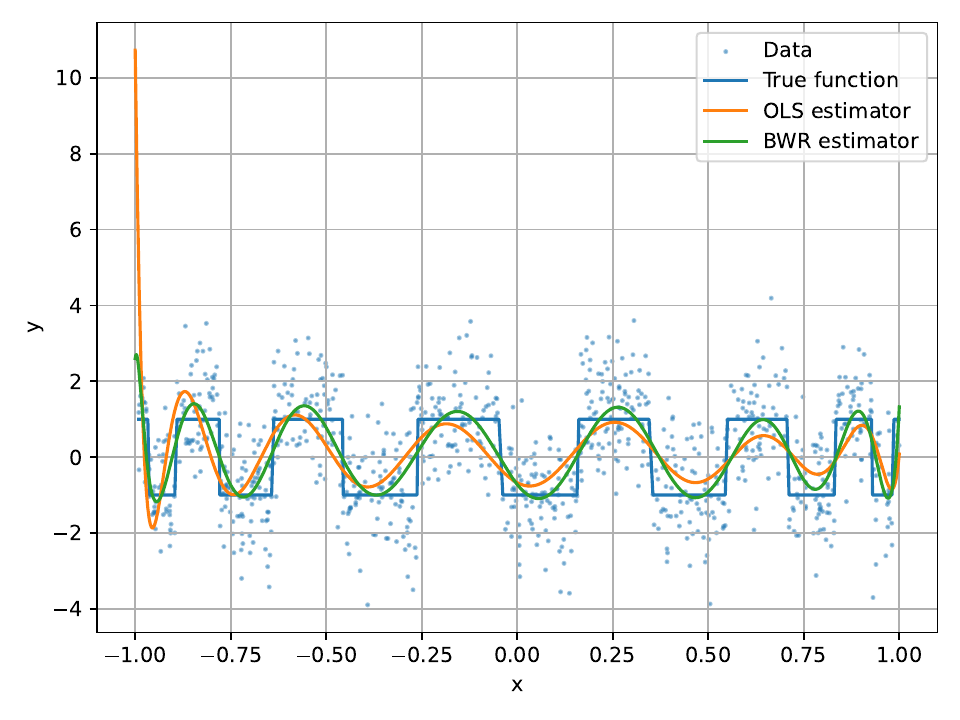}

    \label{fig:imageB}
  \end{minipage}
\caption{OLS and BWR with polynomial features under uniform sampling on $[-1,1]$.}\label{fig:simulation}
\end{figure}}{}}{}
Let $\mu$ be uniform on $[-1,1]$ and $\bm\phi_d(x)=(1,x,\ldots,x^{d-1})^\top$. Write $\Es_{\infty,d}(f)$ for the best uniform error at dimension $d$.
\begin{thm}\label{thm:paper}
For $D=2d$ and the same monomial ordering in the extended space,
\[
\vartheta_{d,2}=d,\qquad
\Lambda_{d,\mu}=\sqrt{8/\pi}\sqrt d+O(1),\qquad
\Lambda_\mu^{\mathrm{Oracle}}\le C_2
\]
for an absolute constant $C_2$.
\end{thm}
The first two norms describe different aspects of polynomial regression. The first controls amplification of noise at the endpoints. The second controls the worst-case deterministic error. Averaging projections of dimensions $d$ through $2d-1$ already achieves the third bound.
\begin{prop}\label[prop]{prop:asympt}
There exists a single $f\in C([-1,1])$ with $\Es_{\infty,d}(f)\to0$ such that, almost surely under \cref{ass:subg}, for BWR with $D=2d$ and input-only optimization tolerances $\tau_n\to0$,
\begin{align*}
\lim_{d\to\infty}\limsup_{n\to\infty}
\|f-\widehat f_{\mathrm{BWR}}\|_\infty&=0,\\
\limsup_{d\to\infty}\frac{\log(d+1)}{\sqrt d}
\left(\lim_{n\to\infty}\|f-\bm\phi_d^\top\htheta_n\|_\infty\right)&=+\infty.
\end{align*}
\end{prop}
This separation holds along a subsequence of dimensions. The order of the limits allows the sample size to grow first for each fixed dimension.

\section{Related works}

The problem we address, while motivated by the goal of designing principled algorithms for bandits and reinforcement learning, has roots in several fields, including mathematical analysis, econometrics, and approximation theory. We provide a brief overview here, with an extended discussion in \cref{sec:related}.

In \emph{mathematical analysis} the problem of projecting onto a linear subspace of $L^\infty(\Xs)$ in a way that minimizes the uniform error has long been a central topic.
Classical results on orthogonal polynomials
\citep{szeg1939orthogonal} 
and Fourier series
\citep{katznelson2004introduction} share  this goal. 
More recently, \cite{kobos2024dimension}  proposed an approach for general feature maps. 
In \emph{econometrics}, a related line of research studies pointwise estimators based on least-squares from noisy samples
\citep{newey1997convergence, belloni2015some, li2020uniform}, which can be naturally adapted to yield uniform convergence guarantees.
Most recently, this problem has resurfaced in \emph{bandits and reinforcement learning} 
under the name misspecified linear function approximation
\citep{du2020good, lattimore2020learning, maran2024local, dong2023does, amortila2024mitigating}.

The specific regularization technique we propose in \cref{sec:improved} is inspired by classical methods for regularizing Fourier series \citep{de1918meilleure, de1919leccons}. Variants of this technique remain an active topic of study in numerical mathematics today \citep{nemeth2016vallee, themistoclakis2017generalized, occorsio2025vallee}.

\section{Conclusion}
The Lebesgue constant measures how the sampling law and the feature space jointly amplify misspecification. A bounded density ratio can coexist with severe instability, while sufficiently small perturbations preserve the order of the original constant. Scalar shrinkage has a minimax limitation on uniformly bounded targets. By preserving the original space and optimizing auxiliary weights, BWR competes with the best population Lebesgue constant in its admissible family. For uniform polynomial regression the population bound improves from order $\sqrt d$ to a constant. The statistical cost of estimating the basis remains relevant when dimension grows with sample size.

{\footnotesize \paragraph{Acknowledgements} 
    Csaba Szepesv\'ari  gratefully acknowledges funding from the Canada CIFAR AI Chairs Program, Amii and NSERC.}
\IfFileExists{references.bib}{\bibliographystyle{plainnat}\bibliography{references}}{

}
\IfFileExists{checklist.tex}{\input{checklist}}{}
\clearpage
\appendix

\section{Related Works}\label{sec:related}

\paragraph{Classical approximation theory.}
The idea of approximating a class of functions with a family of vector spaces in a uniform sense has always been an important topic in mathematical analysis. On the more general level, this theory takes the name of \textit{Kolmogorov's n-width} (\cite{kolmogoroff1936beste}; see \cite{lorentz1966approximation} and \cite{pinkus2012n} for a more modern formalization). The idea, central to this paper, of finding a \textit{linear} operator that well approximates the \textit{non-linear} $L^\infty$ projection operator has also been the main topic of multiple lines of research. In particular, many results about orthogonal polynomials
\cite{szeg1939orthogonal} or Fourier Series \cite{katznelson2004introduction} approximation have this goal. More recently, \cite{kobos2024dimension} studied the problem for general feature maps, investigating the class of linear operators that achieve the lower bound.

\textbf{Asymptotic pointwise and uniform convergence of LS series in the econometric literature}
In the econometric literature, the series least squares (LS) estimators have been analyzed primarily through an asymptotic lens: with the sample size $n\to +\infty$ and the basis dimension $d\to +\infty$, one studies asymptotic Gaussianity of the estimator of the function in each single point. \cite{newey1997convergence} provided seminal results for this literature, which were then improved by \cite{belloni2015some}, who study the role of the Lebesgue constant, and by \cite{li2020uniform}, who generalize the result to time series data.
All these contributions, however, remain \emph{asymptotic}: they provide limiting distributions or rates without explicit high–probability bounds, and—crucially—they do not propose algorithmic modifications capable of \emph{reducing} the amplification factor induced by the Lebesgue constant. 

\textbf{Uniform bounds for linear regression in the context of Online Learning} As anticipated in the introduction, the problem of getting $L^\infty$ bounds for regression over a domain naturally arises in the context of Online Learning with linear function approximation; bandits and RL in particular. 
\cite{du2020good} established the first 
$\sqrt d$ amplification lower bound in some specific cases, which was then refined by \cite{lattimore2020learning}, who also derive the corresponding upper bound of $\sqrt d$
using optimal design. The empirical Lebesgue bound separates the row sum of absolute prediction weights from their Euclidean norm.

\textbf{De la Vallée Poussin approach} The idea to reduce the Lebesgue constant by adding auxiliary features is rooted in a concept that dates back in the history of mathematics to Baron de la Vallée Poussin \citep{de1918meilleure, de1919leccons}. The technique he invented is still studied today in numerical mathematics 
\citep{nemeth2016vallee,themistoclakis2017generalized,occorsio2025vallee}.

\textbf{Finite-sample bounds for ridge regression}
\citet{hsu2014random} gives finite-sample bounds for ridge regression under random design. 
Our fixed-design argument also clarifies the role of leverage. For the vector of prediction weights $a(x)=\Phi(\Phi^\top\Phi)^{-1}\bm\phi(x)$, Cauchy--Schwarz yields
\[
\|a(x)\|_1\le\sqrt n\|a(x)\|_2
=\sqrt{\bm\phi(x)^\top(\Phi^\top\Phi/n)^{-1}\bm\phi(x)}.
\]
Keeping the left side can improve the misspecification term, even when the stochastic term requires the right side.

\section{Projection identities and least squares}\label{sec:olsproof}
\begin{prop}\label[prop]{prop:twoinfinity}
For $\psi=\overline{\bm\phi}$, the projection kernel is $K(x,z)=\psi(x)^\top\psi(z)$. Equation \eqref{eq:twoinf} holds, and \[\Lambda_{d,\mu}=\sup_x\int |K(x,z)|\,d\mu(z).\]
\end{prop}
\Needspace{6\baselineskip}
\begin{proof}
Expanding the projection in the orthonormal basis gives, for each $x$,
\[
 (\Pi_{d,\mu}f)(x)
 =\sum_{j=1}^d\psi_j(x)\int\psi_j(z)f(z)\,d\mu(z)
 =\int K(x,z)f(z)\,d\mu(z).
\]
We can first maximize over $f$ at fixed $x$, since the two suprema commute.

On the unit ball of bounded functions, the triangle inequality bounds the last expression in absolute value by $\int|K(x,z)|\,d\mu(z)$. Equality holds for $f(z)=\operatorname{sign}K(x,z)$. This argument also applies to the weighted kernels used below.

On the $L^2(\mu)$ unit ball, Cauchy--Schwarz gives the norm $\|K(x,\cdot)\|_{L^2(\mu)}$, attained by the normalized kernel row whenever it is nonzero. By orthonormality,
\[
 \int K(x,z)^2\,d\mu(z)
 =\psi(x)^\top\left(\int\psi(z)\psi(z)^\top\,d\mu(z)\right)\psi(x)
 =\|\psi(x)\|_2^2.
\]
Taking the supremum over $x$ in both calculations proves the two identities.
\end{proof}

\subsection{Concentration of the empirical Gram matrix}
We record the estimate used for both OLS and weighted regression. Matrix norms in the proofs below are spectral unless specified otherwise.

\begin{lem}\label{lem:gram}
Let $\psi_1,\ldots,\psi_n\in\R^k$ be independent vectors satisfying $\E[\psi_i\psi_i^\top]=I_k$ and $\|\psi_i\|_2\le L$ almost surely. Set
\[
 V=\frac1n\sum_{i=1}^n\psi_i\psi_i^\top,\qquad r=3L\sqrt{t/n}.
\]
For $t>0$ and $n\ge64L^2t$, with probability at least $1-2ke^{-t}$,
\[
 \|V-I_k\|_2\le r<1/2,\qquad
 \|V^{-1}-I_k\|_2\le\frac{r}{1-r}.
\]
\end{lem}
\Needspace{6\baselineskip}
\begin{proof}
Write $Y_i=\psi_i\psi_i^\top-I_k$. The matrices are centered and self-adjoint. Since $L^2\ge \E\|\psi_i\|_2^2=k$, their norms are bounded by $L^2$. The variance estimate follows from the rank-one identity
\[
 \E Y_i^2
 =\E[\|\psi_i\|_2^2\psi_i\psi_i^\top]-I_k
 \preceq L^2 I_k.
\]
Applying the self-adjoint matrix Bernstein inequality to both signs of the sum (Tropp, \emph{User-Friendly Tail Bounds for Sums of Random Matrices}, 2012, Theorem 6.1) gives
\[
 \|V-I_k\|_2
 \le L\sqrt{2t/n}+\frac{2L^2t}{3n}
 \le r
\]
outside an event of probability at most $2ke^{-t}$. The sample size assumption gives $r\le3/8$. Every eigenvalue of $V$ belongs to $[1-r,1+r]$, so $V$ is invertible and
\[
 \|V^{-1}-I_k\|_2
 =\max_{\lambda\in\operatorname{spec}(V)}\frac{|1-\lambda|}{\lambda}
 \le\frac{r}{1-r}.
\]
\end{proof}

\subsection{Random-design error of ordinary least squares}
\Needspace{6\baselineskip}
\begin{proof}[Proof of \cref{thm:reg}]
Use the population-orthonormal basis $\psi=\overline{\bm\phi}$ and write $\psi_i=\psi(x_i)$. We first separate the observation noise from the fluctuation of the approximation residual. Only the former is centered conditionally on the inputs.

\paragraph{Normal equations.}
Let $\psi^\top\theta_*=\Pi_{d,\mu}f$, $\zeta=f-\Pi_{d,\mu}f$, and $e_i=y_i-f(x_i)$. By \cref{eq:lebbound} and orthogonality,
\[
 \|\zeta\|_\infty\le B,\qquad \E[\psi_i\zeta(x_i)]=0.
\]
With $V$ as in \cref{lem:gram}, define
\[
 z=\frac1n\sum_i\psi_i e_i,\qquad
 b=\frac1n\sum_i\psi_i\zeta(x_i).
\]
On the event of \cref{lem:gram} with $k=d$, the fitted coefficient in this basis is $\theta_*+V^{-1}(z+b)$. Consequently,
\begin{align*}
 \widehat f_n(x)-f(x)
 &=-\zeta(x)+\psi(x)^\top V^{-1}z
   +\psi(x)^\top b+\psi(x)^\top(V^{-1}-I)b.
\end{align*}
The last two terms separate a centered empirical average from a product of two estimation errors.

\paragraph{Observation noise.}
Fix the inputs on the covariance event. The coefficient of $e_i$ at $x$ is $a_i=\psi(x)^\top V^{-1}\psi_i/n$. Its contribution to the conditional variance proxy is determined by
\[
 \sum_i a_i^2
 =\frac1n\psi(x)^\top V^{-1} V V^{-1}\psi(x)
 \le\frac{2L^2}{n}.
\]
Conditional independence and \cref{ass:subg} therefore give
\[
 \sup_x|\psi(x)^\top V^{-1}z|\le 2\sigma L\sqrt{t/n}
\]
with conditional failure probability at most $2|\Xs|e^{-t}$.

\paragraph{Design fluctuation.}
For deterministic $v\in\R^d$, the variables $W_i=v^\top\psi_i\zeta(x_i)$ have zero mean. Their envelope and second moment satisfy
\[
 |W_i|\le BL\|v\|_2,\qquad
 \E W_i^2\le B^2 v^\top\E[\psi_i\psi_i^\top]v=B^2\|v\|_2^2.
\]
Scalar Bernstein bounds their average, with failure probability at most $2e^{-t}$, by
\[
 |v^\top b|\le B\|v\|_2\left(\sqrt{2t/n}+\frac{2Lt}{3n}\right)
 \le3B\|v\|_2\sqrt{t/n}.
\]
Apply this inequality to the $|\Xs|$ vectors $\psi(x)$ and the $d$ coordinate vectors. The two families give, respectively,
\[
 \sup_x|\psi(x)^\top b|\le3BL\sqrt{t/n},
 \qquad \|b\|_2\le3B\sqrt{dt/n}.
\]
The coordinate bound allows us to handle the random inverse without any independence assumption between $b$ and $V$. Indeed,
\begin{align*}
 \sup_x|\psi(x)^\top(V^{-1}-I)b|
 &\le L\|V^{-1}-I\|_2\|b\|_2\\
 &\le 6LrB\sqrt{dt/n}
 =18BL^2\sqrt d\,t/n.
\end{align*}

\paragraph{Combining the events.}
The total failure probability is at most
\[
 2de^{-t}+2|\Xs|e^{-t}+2(|\Xs|+d)e^{-t}\le\delta
\]
by the stated choice of $t$. Adding the three estimates to $\|\zeta\|_\infty\le B$ proves the theorem.
\end{proof}

\section{Changes of design}
\Needspace{6\baselineskip}
\begin{proof}[Proof of \cref{prop:densityratio}]
Write $P=\Pi_{d,\nu}$ and $Q=\Pi_{d,\mu}$. We give two estimates. The first uses the sup norm throughout, while the second controls the change in the fitted function in $L^2(\nu)$ before passing to the sup norm.

\paragraph{Small changes of measure.}
For every $v\in\Fs_d$, the defining orthogonality of $Q$ gives
\[
 \int v(f-Qf)w\,d\nu=\int v(f-Qf)\,d\mu=0.
\]
Thus $P[w(f-Qf)]=0$. Put $h=2w/(C+c)-1$, so $\|h\|_\infty\le\eta$. Since $P$ fixes $Qf$, expanding the preceding identity gives
\[
 0=P[(1+h)(f-Qf)]=Pf-Qf+P[h(f-Qf)].
\]
Moving $Qf$ to the left and bounding the right-hand side yields
\begin{align*}
 \|Qf\|_\infty
 &\le\Lambda\|f\|_\infty+\eta\Lambda\|f-Qf\|_\infty\\
 &\le(1+\eta)\Lambda\|f\|_\infty+\eta\Lambda\|Qf\|_\infty.
\end{align*}
If $\eta\Lambda<1$, we can absorb the last term and take the supremum over the unit ball. This gives the claimed local estimate.

\paragraph{Arbitrary bounded ratios.}
Let $u=f-Pf$ and $g=Qf-Pf$. We may assume $g\ne0$. Normalize $g$ by setting
\[
 v=\frac{g}{\|g\|_{L^2(\nu)}},\qquad
 a=\int v^2w\,d\nu\in[c,C].
\]
Here $v\in\Fs_d$. The two residuals are orthogonal to $v$ under their respective laws, so
\[
 \int uv\,d\nu=0,\qquad \int (u-g)vw\,d\nu=0.
\]
Using the second equality and then the first, we find
\begin{align*}
 a\|g\|_{L^2(\nu)}
 &=\int uvw\,d\nu=\int uv(w-a)\,d\nu\\
 &\le\|u\|_{L^2(\nu)}
 \left(\int v^2(w-a)^2\,d\nu\right)^{1/2}.
\end{align*}
The measure $v^2d\nu$ is a probability law under which $w$ has mean $a$. The pointwise inequality $(C-w)(w-c)\ge0$ gives
\[
 \int v^2(w-a)^2\,d\nu
 \le(C+c)a-cC-a^2=(C-a)(a-c).
\]
Dividing by $a^2$ and completing the square gives the uniform estimate
\[
 \frac{(C-a)(a-c)}{a^2}
 =\frac{(C-c)^2}{4cC}
 -cC\left(\frac1a-\frac{C+c}{2cC}\right)^2.
\]
Finally, $Pg=g$ and orthogonal projection is contractive in $L^2(\nu)$. Hence
\[
 \|g\|_\infty
 \le L\|g\|_{L^2(\nu)}
 \le L\frac{C-c}{2\sqrt{cC}}\|u\|_{L^2(\nu)}
 \le L\frac{C-c}{2\sqrt{cC}}\|f\|_\infty.
\]
Adding $\|Pf\|_\infty\le\Lambda\|f\|_\infty$ proves the unconditional bound.

\end{proof}

\Needspace{6\baselineskip}
\begin{proof}[Proof of \cref{thm:shift}]
We arrange the points in pairs. The two signs within a pair cancel the cross terms in the Gram matrix under $\nu$. A change of their relative masses couples consecutive coordinates under $\mu$.

\paragraph{Construction.}
Set $m=d-1$, $r=4/\eta$ and $Z=\sum_{i=0}^{m-1}r^{-2i}$. Index the coordinates of $\R^d$ from $0$ to $m$. At level $0\le i<m$, define two points indexed by $s=\pm1$ and set

\[
\bm\phi(i,s)=r^i(e_i+s e_{i+1}),\quad
\nu(i,s)=r^{-2i}/(2Z),\quad \mu(i,s)=(1+s\eta)\nu(i,s).
\]
Both laws assign total mass $r^{-2i}/Z$ to level $i$. Their ratio is $1+s\eta$ at each point, as required.

\paragraph{The reference design.}
Summing the two outer products at level $i$ gives
\[
 Z\sum_{s=\pm1}\nu(i,s)\bm\phi(i,s)\bm\phi(i,s)^\top
 =e_ie_i^\top+e_{i+1}e_{i+1}^\top.
\]
Thus $ZV_\nu=\operatorname{diag}(a_0,\ldots,a_m)$, where $a_0=a_m=1$ and all interior entries equal two.

Fix a row $(i,s)$ of the projection. Its entry at $(j,t)$ is
\[
 \nu(j,t)\bm\phi(i,s)^\top V_\nu^{-1}\bm\phi(j,t)
 =\frac{r^{i-j}}2(e_i+s e_{i+1})^\top
 \operatorname{diag}(a_0^{-1},\ldots,a_m^{-1})(e_j+t e_{j+1}).
\]
Only levels sharing a coordinate with $i$ contribute. At $j=i$ the absolute row sum over both signs is
\[
 \frac12\sum_{t=\pm1}|a_i^{-1}+st a_{i+1}^{-1}|
 =\max\{a_i^{-1},a_{i+1}^{-1}\}\le1.
\]
At the preceding level the shared coordinate is interior, giving $r/2$ when that level exists. The following level similarly contributes $1/(2r)$. Taking the maximum over rows gives
\[
 \Lambda_{d,\nu}\le1+r/2+1/(2r)\le4/\eta.
\]

\paragraph{The perturbed design.}
Under $\mu$, the sum for each pair acquires the additional term
$\eta(e_ie_{i+1}^\top+e_{i+1}e_i^\top)$. Hence
\[
 B:=ZV_\mu=
 \begin{pmatrix}
 1&\eta&&&\\
 \eta&2&\eta&&\\
 &\ddots&\ddots&\ddots&\\
 &&\eta&2&\eta\\
 &&&\eta&1
 \end{pmatrix}.
\]
The comparison $V_\mu\succeq(1-\eta)V_\nu$ ensures positive definiteness.

Choose a target supported on the first pair, with
\[
 f(0,s)=\frac{s-\eta}{1+\eta},\qquad f(i,s)=0\quad(i>0).
\]
Its sup norm is one. The identity $(1+s\eta)(s-\eta)=s(1-\eta^2)$ makes the normal equations particularly simple:
\[
 B\theta
 =\frac{1-\eta}{2}\sum_{s=\pm1}s(e_0+s e_1)
 =(1-\eta)e_1.
\]
We need the last coordinate of this solution. For $(B^{-1})_{m,1}$ the cofactor deletes row $1$ and column $m$. Expanding the remaining determinant from its last row picks up $m-1$ successive factors $\eta$, leaving the entry $a_0=1$. Hadamard's inequality therefore yields
\[
 |\theta_m|=(1-\eta)\frac{\eta^{m-1}}{\det B}
 \ge(1-\eta)\left(\frac{\eta}{2}\right)^{m-1}.
\]
The two predictions at the last level differ by $2r^{m-1}\theta_m$. At least one has magnitude at least half this difference in absolute value. Consequently
\[
 \Lambda_{d,\mu}\ge r^{m-1}|\theta_m|
 \ge(1-\eta)(r\eta/2)^{m-1}=(1-\eta)2^{d-2}.
\]

\end{proof}

\section{Scalar and weighted regularization}
\Needspace{6\baselineskip}
\begin{proof}[Proof of \cref{thm:lowridge}]
Write $a=(1+\lambda)^{-1}$, so $P^\lambda=a\Pi_{d,\mu}$. We use two families of targets. Since $R_\epsilon$ takes a supremum over the entire class, each family gives a lower bound on the same quantity.

\paragraph{Shrinkage on the base space.}
Take any $f\in\Fs_d$ with $\|f\|_\infty=1$. This target belongs to $\Gs_\epsilon$ because its approximation error is zero. Since $\Pi_{d,\mu}f=f$,
\[
 R_\epsilon(\lambda)\ge\|f-af\|_\infty=1-a.
\]

\paragraph{Amplification of the residual.}
For any $\|h\|_\infty\le1$, the function $f=\epsilon h$ also belongs to $\Gs_\epsilon$, as witnessed by the zero approximant. The reverse triangle inequality gives
\[
 R_\epsilon(\lambda)\ge\epsilon\|h-a\Pi_{d,\mu}h\|_\infty
 \ge\epsilon\big(a\|\Pi_{d,\mu}h\|_\infty-1\big).
\]
Taking the supremum over $h$ gives $\epsilon(a\Lambda-1)$. Combining the two lower bounds proves the first assertion.

\paragraph{Optimizing the scalar penalty.}
For $\Lambda\ge2$, the decreasing function $1-a$ and the increasing function $\epsilon(a\Lambda-1)$ cross in $(0,1]$ at
\[
 a_*=\frac{1+\epsilon}{1+\epsilon\Lambda}.
\]
Their maximum is minimized at $a_*$. Consequently,
\[
 \inf_{\lambda\ge0} R_\epsilon(\lambda)
 \ge\frac{\epsilon(\Lambda-1)}{1+\epsilon\Lambda}
 \ge\frac14\min\{1,\epsilon\Lambda\}.
\]
For the upper bound, $\lambda=0$ gives $R_\epsilon(0)\le(1+\Lambda)\epsilon$ by \cref{eq:lebbound}. Also $R_\epsilon(\lambda)\le1+a\Lambda$ uniformly over the class. Letting $\lambda\to\infty$ and taking the better of these bounds proves the claimed order.
\end{proof}

\subsection{Prediction conditional on the inputs}
\Needspace{6\baselineskip}
\begin{proof}[Proof of \cref{leb:one}]
Ordered Gram--Schmidt preserves the span of the first $d$ features. For every $g\in\Fs_d$, the coefficients beyond index $d$ therefore vanish, and the first $d$ multipliers equal one. In particular,
\[
 \Pi_{\bm\alpha,\mu}^{\mathrm{Ridge}}g
 =\sum_{j=1}^d\overline\phi_j
 \langle \overline\phi_j,g\rangle_{L^2(\mu)}=g.
\]
The result follows from \cref{lem:lebesgue}. The same argument applies to the empirical operator whenever the design has full rank.
\end{proof}

\Needspace{6\baselineskip}
\begin{proof}[Proof of \cref{thm:opkill}]
Condition on the inputs. This fixes the empirical features $u$, the diagonal matrix $A=I_{\bm\alpha}$, and the prediction weights. Put
\[
 e_i=y_i-f(x_i),\qquad z=\frac1n\sum_i u(x_i)e_i.
\]
Substituting $y_i=f(x_i)+e_i$ into \eqref{eq:finalest} yields
\[
 \widehat f_{\bm\alpha}(x)-f(x)
 =\Pi_{\bm\alpha,\mu_n}^{\mathrm{Ridge}}f(x)-f(x)
 +u(x)^\top A z.
\]
The preceding reproduction argument bounds the first term uniformly by $(1+\Lambda_{\bm\alpha,\mu_n})\Es_\infty(f)$. We now bound the noise term.

\paragraph{Concentration in a fixed direction.}
For any vector $v$ fixed given the design, conditional independence implies
\begin{align*}
 \E[\exp(\lambda v^\top z)\mid x_1,\ldots,x_n]
 &\le\exp\left(\frac{\lambda^2\sigma^2}{2n^2}
 \sum_i(v^\top u(x_i))^2\right)\\
 &=\exp\left(\frac{\lambda^2\sigma^2\|v\|_2^2}{2n}\right).
\end{align*}
The equality uses $n^{-1}\sum_i u(x_i)u(x_i)^\top=I_D$.

\paragraph{Uniform control.}
For finite $\Xs$, apply the tail bound to $v=A u(x)$ at each point. Since $\|A u(x)\|_2\le\widehat L$, a union bound yields
\[
 \sup_x|u(x)^\top A z|\le
 \sigma\widehat L\sqrt{2\log(2|\Xs|/\delta)/n}.
\]
For an infinite domain, take a Euclidean $1/2$-net $\mathcal N$ of the unit sphere of cardinality at most $5^D$. Approximating the direction $z/\|z\|_2$ when $z\ne0$ gives
\[
 \|z\|_2\le\max_{v\in\mathcal N}|v^\top z|+\tfrac12\|z\|_2.
\]
We can therefore bound $\sup_x|u(x)^\top A z|$ by $2\widehat L\max_{v\in\mathcal N}|v^\top z|$. A union bound over the net gives the second branch of $b_D(\delta)$. Each case has conditional failure probability at most $\delta$.
\end{proof}

\Needspace{6\baselineskip}
\begin{proof}[Proof of \cref{thm:reg2}]
Take $D=d$ and $A=I_d$. In the empirical orthonormal basis the normal matrix for the mean squared loss is the identity, so \eqref{eq:finalest} is precisely the OLS estimator. The finite-domain branch of \cref{thm:opkill} now gives the result.
\end{proof}

\subsection{Estimating the Lebesgue constant}

\Needspace{6\baselineskip}
\begin{proof}[Proof of \cref{prop:empleb}]
The empirical kernel differs from its population counterpart in two ways. Gram--Schmidt uses the observed inputs, and the absolute kernel row is averaged over those same inputs. We separate these effects by introducing an intermediate quantity that uses the population basis and the empirical measure.

Write $\psi=\overline{\bm\phi}_D$, $u=\widehat{\bm\phi}_D$ and $A=I_{\bm\alpha}$. For fixed $x$ define
\begin{align*}
 F_A(x)&=\int|\psi(x)^\top A\psi(z)|\,d\mu(z),\\
 \widetilde F_A(x)&=\frac1n\sum_i|\psi(x)^\top A\psi(x_i)|,\\
 \widehat F_A(x)&=\frac1n\sum_i|u(x)^\top A u(x_i)|.
\end{align*}
The kernel identity of \cref{prop:twoinfinity} gives
\begin{equation}\label{eq:splitbasis}
 |\Lambda_{\bm\alpha,\mu_n}-\Lambda_{\bm\alpha,\mu}|
 \le\|\widehat F_A-\widetilde F_A\|_\infty+
 \|\widetilde F_A-F_A\|_\infty.
\end{equation}

\paragraph{Step 1. Relate the two bases.}
Apply \cref{lem:gram} with $k=D$ and $t=\log(8D/\delta)$. Except on an event of probability at most $\delta/4$,
\[
 V=\frac1n\sum_i\psi(x_i)\psi(x_i)^\top,\qquad
 \|V-I\|_2\le r=3L\sqrt{t/n}<1/2.
\]
On this event write $V=T^\top T$, with $T$ upper triangular and positive diagonal. We claim that
\[
 u(x)=T^{-\top}\psi(x).
\]
Indeed, the right-hand side has empirical Gram matrix $T^{-\top}VT^{-1}=I$. Its $j$th component is a linear combination of the first $j$ population features with positive coefficient on the $j$th feature. This characterizes the ordered Gram--Schmidt basis uniquely. In particular, $T$ acts on the already normalized population features, while $R_n$ in \eqref{eq:finalest} acts on the original features.

Since $\|u(x)\|_2^2=\psi(x)^\top V^{-1}\psi(x)$, the spectral bounds imply
\[
 \frac L{\sqrt{1+r}}\le \widehat L\le\frac L{\sqrt{1-r}}.
\]
Thus $\widehat L\le\sqrt2 L$ and $|\widehat L-L|\le2rL$.

\paragraph{Step 2. Control the triangular factor.}
For a general diagonal $A$, the change of basis involves $TAT^\top$. We therefore need a bound on $\|T-I\|_2$ itself.

Let $U(H)$ retain the strict upper triangle of $H$ and half its diagonal. We first verify
\[
 \|U(H)\|_2\le (1+\lceil\log_2 D\rceil)\|H\|_2.
\]
Pad $H$ by zeros to the next power of two. Split it into four equal blocks, keep the upper-right block and recurse on the two diagonal blocks. At a fixed depth, the retained blocks act on disjoint input and output coordinates. The norm of their sum is the largest block norm, at most $\|H\|_2$. Adding the contributions from all depths and the half diagonal proves the inequality.

Now interpolate between $I$ and $V$. For $0\le s\le1$ let
\[
 T_s^\top T_s=I+s(V-I),\qquad T_0=I,\quad T_1=T.
\]
The Cholesky recursion is differentiable along this positive definite path. Differentiating and multiplying on the left by $T_s^{-\top}$ and on the right by $T_s^{-1}$ gives
\[
 (T_s'T_s^{-1})^\top+T_s'T_s^{-1}
 =T_s^{-\top}(V-I)T_s^{-1}.
\]
As $T_s'T_s^{-1}$ is upper triangular, applying $U$ recovers this matrix exactly. Therefore
\begin{align*}
 \|T_s'\|_2
 &\le (1+\lceil\log_2 D\rceil)
 \|T_s^{-1}\|_2^2\,\|V-I\|_2\,\|T_s\|_2\\
 &\le (1+\lceil\log_2 D\rceil)\frac{r\sqrt{1+r}}{1-r}.
\end{align*}
Integrating over $s$ gives $\|T-I\|_2\le C r\log(2D)$ for a universal $C$.

\paragraph{Step 3. Bound the change of basis.}
Since $\psi=T^\top u$, the difference of the two kernels at $(x,x_i)$ is $u(x)^\top H u(x_i)$, where
\[
 H=A-TAT^\top=(I-T)A+TA(I-T^\top).
\]
Using $\|A\|_2\le1$ gives $\|H\|_2\le(1+\|T\|_2)\|T-I\|_2$. To avoid paying an additional dimension factor, apply Cauchy--Schwarz to the empirical average:
\begin{align*}
 |\widehat F_A(x)-\widetilde F_A(x)|
 &\le\frac1n\sum_i |u(x)^\top H u(x_i)|\\
 &\le\left(u(x)^\top H
 \left[\frac1n\sum_i u(x_i)u(x_i)^\top\right] H^\top u(x)\right)^{1/2}\\
 &=\|H^\top u(x)\|_2\\
 &\le C'\widehat L r\log(2D).
\end{align*}
This estimate holds simultaneously for all $x$ and all admissible $A$ on the covariance event.

\paragraph{Step 4. Bound the integration error.}
For each $x$ and $A$, the vector $v=A\psi(x)$ lies in the deterministic ball of radius $L$. Thus the second term of \eqref{eq:splitbasis} is bounded uniformly by
\[
 S=\sup_{\|v\|_2\le L}
 \left|\frac1n\sum_i |v^\top\psi(x_i)|
 -\int|v^\top\psi(z)|\,d\mu(z)\right|.
\]
Let $\xi_1,\ldots,\xi_n$ be independent Rademacher signs independent of the inputs. Symmetrization followed by contraction for the absolute value gives
\begin{align*}
 \E S
 &\le 2\E\sup_{\|v\|_2\le L}
 \left|\frac1n\sum_i\xi_i|v^\top\psi(x_i)|\right|\\
 &\le 4\E\sup_{\|v\|_2\le L}
 \left|\frac1n\sum_i\xi_i v^\top\psi(x_i)\right|\\
 &=4L\,\E\left\|\frac1n\sum_i\xi_i\psi(x_i)\right\|_2.
\end{align*}
The cross terms vanish after averaging over the signs, so
\[
 \E\left\|\frac1n\sum_i\xi_i\psi(x_i)\right\|_2^2
 =\frac1{n^2}\sum_i\E\|\psi(x_i)\|_2^2=\frac Dn.
\]
Each absolute inner product belongs to $[0,L^2]$. Changing one observation alters $S$ by at most $L^2/n$. McDiarmid's inequality therefore gives, with probability at least $1-\delta/2$,
\[
 S\le4L\sqrt{D/n}+L^2\sqrt{\frac{\log(2/\delta)}{2n}}.
\]

\paragraph{Step 5. Combine the estimates.}
On the intersection of the two events, the left side of the proposition is at most
\[
 2rL+C'\widehat Lr\log(2D)+4L\sqrt{D/n}
 +L^2\sqrt{\frac{\log(2/\delta)}{2n}}.
\]
Substitute $r=3L\sqrt{t/n}$ and use $\widehat L\le\sqrt2L$ and $D\le L^2$. The result follows upon increasing the absolute constant $C_1$. The total failure probability is at most $\delta/4+\delta/2\le\delta$.

\end{proof}

\subsection{Optimization of the empirical weights}
\begin{procedure}[Projected subgradient minimization]\label{alg:subg}
For a full-rank design with $D>d$, compute $u$ and $\widehat L$ from the inputs. Given an iteration count $I\ge1$, set
$\bm\alpha^{(0)}=(\bm{1}_d,\bm{0}_{D-d})$ and $h=\sqrt{D-d}/(\widehat L\sqrt I)$.
For $j=0,\ldots,I-1$ choose a subgradient $g_j$ of the ambient objective at $\bm\alpha^{(j)}$ and update
\[
\bm\alpha^{(j+1)}=\operatorname{proj}_{\As_d^D}(\bm\alpha^{(j)}-h g_j).
\]
The Euclidean projection resets the first $d$ entries to one and clips the remaining entries to $[0,1]$. Return $\widehat{\bm\alpha}=I^{-1}\sum_{j=0}^{I-1}\bm\alpha^{(j)}$.
\end{procedure}

\Needspace{6\baselineskip}
\begin{proof}[Proof of \cref{prop:convex,thm:convergencegrad}]
Extend $J$ to $\R^D$ by the same absolute kernel formula. For each $x$, define
\[
 J_x(a)=\frac1n\sum_i|u(x)^\top\operatorname{diag}(a)u(x_i)|.
\]
Each summand is the absolute value of a linear function of $a$. Convexity is preserved by averaging and by taking $J(a)=\sup_x J_x(a)$.

\paragraph{Size of the subgradients.}
For a displacement $b\in\R^D$, set $v=\operatorname{diag}(b)u(x)$. The reverse triangle inequality and empirical orthonormality give
\begin{align*}
 |J_x(a+b)-J_x(a)|
 &\le \frac1n\sum_i|v^\top u(x_i)|\\
 &\le\left(\frac1n\sum_i(v^\top u(x_i))^2\right)^{1/2}\\
 &=\|v\|_2\le\widehat L\|b\|_2.
\end{align*}
Taking the supremum proves the same Lipschitz bound for $J$. In particular, every subgradient of this ambient function has norm at most $\widehat L$.

If $x_*$ attains the supremum, choose
$s_i=\operatorname{sign}(u(x_*)^\top\operatorname{diag}(a)u(x_i))$, taking zero at a zero entry. A subgradient is then
\[
 g_j=\frac1n\sum_i s_i u_j(x_*)u_j(x_i),\qquad 1\le j\le D.
\]
Indeed, this vector supports $J_{x_*}$ at $a$, and $J$ agrees with $J_{x_*}$ at $a$ and dominates it everywhere else.

\paragraph{Optimization error.}
Let $a_*$ minimize $J$ on the compact feasible set and write $a_j=\bm\alpha^{(j)}$. The Euclidean projection fixes $a_*$ and is nonexpansive. Thus
\begin{align*}
 \|a_{j+1}-a_*\|_2^2
 &\le\|a_j-hg_j-a_*\|_2^2\\
 &=\|a_j-a_*\|_2^2-2h\langle g_j,a_j-a_*\rangle+h^2\|g_j\|_2^2\\
 &\le\|a_j-a_*\|_2^2-2h(J(a_j)-J(a_*))+h^2\widehat L^2.
\end{align*}
Here $g_j$ denotes the subgradient vector at iteration $j$. Summing over $j$ telescopes the squared distances. Since only $D-d$ coordinates vary, the squared diameter of the feasible set is $D-d$. Convexity at the returned average now gives
\[
 J(\widehat{\bm\alpha})-J(a_*)
 \le\frac1I\sum_{j=0}^{I-1}(J(a_j)-J(a_*))
 \le\frac{D-d}{2hI}+\frac{h\widehat L^2}{2}.
\]
The chosen step size makes the two terms equal, yielding $\widehat L\sqrt{(D-d)/I}$.

\end{proof}

\Needspace{6\baselineskip}
\begin{proof}[Proof of \cref{thm:BWRfinal}]
Fix a population minimizer $\bm\alpha^*$. It exists because the feasible set is compact and the population objective is continuous by the same row-wise estimate as in \cref{prop:convex}, with $\mu$ in place of $\mu_n$.

\paragraph{Comparison on the observed design.}
Apply \cref{prop:empleb} with failure probability $\delta/2$. On its event the empirical basis exists, $\widehat L\le\sqrt2L$, and
\begin{align*}
 J(\widehat{\bm\alpha})
 &\le \min_{\bm\alpha\in\As_d^D}J(\bm\alpha)+\tau\\
 &\le J(\bm\alpha^*)+\tau\\
 &\le\Lambda_{\bm\alpha^*,\mu}+\Delta_n(\delta/2)+\tau\\
 &=\Lambda_\mu^{\mathrm{Oracle}}+\Delta_n(\delta/2)+\tau.
\end{align*}
The first inequality uses the optimization guarantee. The third is the only comparison between empirical and population quantities, and it is evaluated at the fixed population minimizer.

\paragraph{Prediction error.}
Conditional on any such design, the chosen weights are fixed because their selection uses only the inputs. Apply \cref{thm:opkill} with failure probability $\delta/2$ to obtain
\begin{align*}
 \|f-\widehat f_{\mathrm{BWR}}\|_\infty
 &\le(1+J(\widehat{\bm\alpha}))\Es_\infty(f)
 +\frac{\sigma\widehat L b_D(\delta/2)}{\sqrt n}\\
 &\le(1+\Lambda_\mu^{\mathrm{Oracle}}+\Delta_n(\delta/2)+\tau)\Es_\infty(f)
 +\frac{\sqrt2\,\sigma L b_D(\delta/2)}{\sqrt n}.
\end{align*}
Integrating the conditional failure probability over the good designs and adding the probability of a bad design gives total failure probability at most $\delta$.

\end{proof}

\subsection{A fixed-dimensional obstruction}\label{sec:sharp}
We exhibit a noiseless problem in which estimating a single frequency causes a fluctuation of order $L^2/\sqrt n$ in the prediction error. Here there are no free weights to optimize.

\paragraph{Two-point design.}
For integer $M\ge2$, take $d=D=1$ and
\[
 \phi(a)=1,\qquad \phi(b)=M,\qquad
 \mu(b)=p=M^{-2},\qquad f\equiv1 .
\]
Then $L=M/\sqrt{1-p+pM^2}\asymp M$. If a design assigns mass $q$ to $b$, the population normal equation for this target gives
\[
 \theta(q)=\frac{1-q+Mq}{1-q+M^2q}.
\]
All entries of the projection kernel are positive, and its largest row integral occurs at $b$. Thus the Lebesgue constant equals the prediction at $b$:
\[
 F(q)=M\theta(q),\qquad
 F'(q)=-\frac{M^2(M-1)}{(1+(M^2-1)q)^2}.
\]

\paragraph{Fluctuations of the rare point.}
Take $n=M^3$, write $\widehat p$ for the empirical frequency of $b$, and let $s_n=\sqrt{p(1-p)/n}$. Since $np(1-p)\to\infty$, the binomial central limit theorem gives
\[
 \liminf_{M\to\infty}\Prob\{s_n\le p-\widehat p\le2s_n\}>0.
\]
On this event the entire interval $[\widehat p,p]$ lies in $[0,M^{-2}]$, where $|F'|\ge M^3/8$. By the mean value theorem,
\[
 F(\widehat p)-F(p)\ge M^3s_n/8\gtrsim M^2/\sqrt n.
\]
The zero approximant gives $\Es_\infty(f)\le1$. Evaluating the fitted function at $b$ therefore yields
\begin{align*}
 \|\widehat f_{\mathrm{BWR}}-f\|_\infty
 -(1+F(p))\Es_\infty(f)
 &\ge F(\widehat p)-1-(1+F(p))\\
 &\ge M^3s_n/8-2.
\end{align*}
This lower bound grows as $\sqrt M$, whereas $L/\sqrt n$ decays as $1/\sqrt M$. Hence a leading design term proportional to $L/\sqrt n$, even up to logarithms, cannot hold uniformly.

\paragraph{Adding a free weight.}
For $D=2>d=1$, give a third point half the total probability and preserve the conditional law on the original pair. Extend the first feature and target by zero there and use the new point's indicator as the second feature. The columns have disjoint supports, so every admissible weight gives the same predictions on the pair. The oracle row maximum is still $F(p)$ because the second weight can be set to zero.

With probability tending to one, the number of observations in the pair belongs to $[n/3,2n/3]$. Conditional on any such count the frequency calculation above applies with that count in place of $n$. The order of the fluctuation is unchanged.

\section{Polynomial regression}\label{sec:polyproof}
\Needspace{6\baselineskip}
\begin{proof}[Proof of \cref{thm:paper}]
Let $P_j$ denote the Legendre polynomial of degree $j$ normalized by $P_j(1)=1$. Under $d\mu(y)=dy/2$, the orthonormal functions are $\sqrt{2j+1}P_j$. The kernel for dimension $k$ is therefore
\[
 K_k(x,y)=\sum_{j=0}^{k-1}(2j+1)P_j(x)P_j(y).
\]
Since $|P_j(x)|\le1$ and all terms attain equality at $x=1$,
\[
 \vartheta_{d,2}^2
 =\sup_x\sum_{j=0}^{d-1}(2j+1)P_j(x)^2
 =\sum_{j=0}^{d-1}(2j+1)=d^2.
\]
To evaluate the Lebesgue constant, we need the integral of the absolute kernel row. We first locate the maximizing row for both the ordinary and the averaged kernel.

\paragraph{Reduction to the endpoint.}
Consider any finite sum $K(x,y)=\sum_j b_jP_j(x)P_j(y)$. Let $Y$ and $\Theta$ be independent and uniform on $[-1,1]$ and $[0,2\pi]$, respectively. For fixed $x$, set
\[
 Z_x=xY+\sqrt{1-x^2}\sqrt{1-Y^2}\cos\Theta.
\]
The Legendre product formula (NIST DLMF, \href{https://dlmf.nist.gov/18.17.E5}{18.17.5} with parameter $1/2$) states that
\[
 P_j(x)P_j(Y)=\E[P_j(Z_x)\mid Y].
\]
Multiplying by $b_j$ and summing gives $K(x,Y)=\E[K(1,Z_x)\mid Y]$.

To see why $Z_x$ has the same law as $Y$, write it as a scalar product
\[
 Z_x=\left\langle
 (\sqrt{1-x^2},0,x),
 (\sqrt{1-Y^2}\cos\Theta,\sqrt{1-Y^2}\sin\Theta,Y)
 \right\rangle.
\]
The second vector is uniform on the unit sphere because the surface area element in height and azimuth coordinates is $dy\,d\theta$. By rotational invariance its projection onto the first unit vector has the same law as its third coordinate. Conditional Jensen now gives
\[
 \E|K(x,Y)|
 \le \E|K(1,Z_x)|
 =\E|K(1,Y)|.
\]
Equality is achieved at $x=1$, so it suffices to evaluate that row.

\paragraph{The ordinary projection.}
At the endpoint, Christoffel--Darboux and the Legendre--Jacobi identity yield
\[
 K_k(1,y)=k\frac{P_{k-1}(y)-P_k(y)}{1-y}
 = kP_{k-1}^{(1,0)}(y),
\]
with continuous extension at $y=1$. Here $P_{k-1}^{(1,0)}$ is the Jacobi polynomial. Using the endpoint reduction with $k=d$ gives

\[
\Lambda_{d,\mu}=\frac d2\int_{-1}^1|P_{d-1}^{(1,0)}(y)|\,dy
=\sqrt{8/\pi}\sqrt d+O(1).
\]
The integral is precisely $L_{d-1}$ in Qu and Wong,
\href{https://msp.org/pjm/1988/135-1/pjm-v135-n1-p09-s.pdf}{\emph{Szeg\H{o}'s conjecture on Lebesgue constants for Legendre series}},
Pacific J. Math. 135 (1988), pp.~157--158, equations (1.4) and (1.10), after $y=\cos\theta$.

\paragraph{An admissible average.}
Consider the kernel
\[
 H(x,y)=\frac1d\sum_{k=d}^{2d-1}K_k(x,y).
\]
The multiplier of the feature of degree $j$ is the fraction of indices $k$ for which $j<k$. Explicitly, for $0\le j<2d$,
\[
 \alpha_{j+1}=
 \begin{cases}
 1,&0\le j<d,\\
 (2d-1-j)/d,&d\le j<2d.
 \end{cases}
\]
All multipliers belong to $[0,1]$ and the first $d$ are one. Bounding the Lebesgue constant of $H$ thus suffices to bound the oracle.

Let $b=2d-1$. Summing the endpoint identity and collecting equal degrees gives
\begin{align*}
 d(1-y)H(1,y)
 &=\sum_{k=d}^{b} k(P_{k-1}(y)-P_k(y))\\
 &=dP_{d-1}(y)+\sum_{k=d}^{b-1}P_k(y)-bP_b(y).
\end{align*}
The coefficient at each interior degree has dropped to one. This cancellation allows us to control the integral away from the endpoint.

\paragraph{Integration near and away from the endpoint.}
Assume $d\ge2$, since the case $d=1$ is immediate. For $0\le\theta\le 1/d$, use $|K_k(1,\cos\theta)|\le k^2$ to obtain
\[
 \frac12\int_0^{1/d}|H(1,\cos\theta)|\sin\theta\,d\theta
 \le 2d^2\int_0^{1/d}\theta\,d\theta=1.
\]
For the remaining interval use Bernstein's inequality for Legendre polynomials (see \citet{szeg1939orthogonal}),
\[
 |P_k(\cos\theta)|\le C((k+1)\sin\theta)^{-1/2},
 \qquad 0<\theta<\pi.
\]
In the telescoping identity all degrees are at least $d-1$ and the sum of absolute coefficients is at most $4d$. Dividing by $d(1-\cos\theta)$ gives
\[
 |H(1,\cos\theta)|
 \le\frac{4C}{\sqrt d(1-\cos\theta)\sqrt{\sin\theta}}.
\]
Using $\sin\theta\le\theta$ and $1-\cos\theta\ge 2\theta^2/\pi^2$ on $[0,\pi]$, we obtain
\begin{align*}
 \frac12\int_{1/d}^{\pi}|H(1,\cos\theta)|\sin\theta\,d\theta
 &\le \frac{C'}{\sqrt d}\int_{1/d}^{\pi}\theta^{-3/2}\,d\theta\\
 &\le 2C'.
\end{align*}
The two bounds are independent of $d$. Applying the endpoint reduction to $H$ proves the oracle bound.

\end{proof}

\Needspace{6\baselineskip}
\begin{proof}[Proof of \cref{prop:asympt}]
We construct one continuous target using only the population projections. Once this target is fixed, we take the sample size to infinity separately for each dimension.

\paragraph{The projection norm on continuous functions.}
The maximizing sign of a kernel row need not be continuous. To obtain the same norm on $C([-1,1])$, fix $d$ and use the continuous functions
\[
 h_\epsilon(y)=\frac{K_d(1,y)}{|K_d(1,y)|+\epsilon},\qquad\epsilon>0.
\]
They have sup norm at most one. By dominated convergence,
\[
 (\Pi_{d,\mu}h_\epsilon)(1)
 =\int\frac{K_d(1,y)^2}{|K_d(1,y)|+\epsilon}\,d\mu(y)
 \longrightarrow\int|K_d(1,y)|\,d\mu(y)=\Lambda_{d,\mu}.
\]
The opposite bound follows by restricting the domain of the operator. Thus its norm on continuous functions is exactly $\Lambda_{d,\mu}$.

\paragraph{One target for all dimensions.}
On the Banach space $C([-1,1])$ define
\[
 T_d=\frac{\log(d+1)}{\sqrt d}(I-\Pi_{d,\mu}).
\]
Each $T_d$ is bounded. By the reverse triangle inequality and \cref{thm:paper},
\[
 \|T_d\|\ge\frac{\log(d+1)}{\sqrt d}(\Lambda_{d,\mu}-1)
 \longrightarrow+\infty.
\]
The uniform boundedness principle (Banach--Steinhaus) gives a single continuous $f$ for which $\sup_d\|T_df\|_\infty=\infty$. Each individual term is finite, hence
\[
 \limsup_{d\to\infty}\frac{\log(d+1)}{\sqrt d}
 \|f-\Pi_{d,\mu}f\|_\infty=+\infty.
\]
At the same time, Weierstrass approximation gives $\Es_{\infty,d}(f)\to0$.

\paragraph{Passing to the estimators.}
For fixed $d$, the empirical Gram matrix and response moments converge almost surely by the strong law. Since the population matrix is invertible and the features are bounded, convergence of the coefficients implies uniform convergence of the fitted function. Therefore
\[
 \lim_{n\to\infty}\|f-\bm\phi_d^\top\htheta_n\|_\infty
 =\|f-\Pi_{d,\mu}f\|_\infty
 \quad\text{almost surely}.
\]
For BWR take $D=2d$ and $\delta_n=n^{-2}$ for $n\ge2$. At fixed $d$ the sample size requirement in \cref{thm:BWRfinal} eventually holds, and its remainder terms vanish because
\[
 \Delta_n(\delta_n/2)=O_d(\sqrt{\log n/n}),\qquad
 \frac{b_D(\delta_n/2)}{\sqrt n}=O_d(\sqrt{\log n/n}),
 \qquad\tau_n\to0.
\]
Since $\sum_n\delta_n<\infty$, Borel--Cantelli and \cref{thm:paper} yield
\[
 \limsup_{n\to\infty}\|f-\widehat f_{\mathrm{BWR}}\|_\infty
 \le (1+C_2)\Es_{\infty,d}(f)
 \quad\text{almost surely}.
\]
Intersect these probability-one events over the countably many dimensions. On this common event the OLS identity gives the asserted divergent subsequence, while the BWR upper bound tends to zero with $d$. No convergence of the optimizing weights is required.

\end{proof}

\section{Independent random features}\label{sec:random}
\begin{prop}\label[prop]{prop:randombas}
Let $\mu$ be uniform on $k$ points. Assume that the entries of $\Phi\in\R^{k\times d}$ are independent, centered, have unit variance and are bounded by $B$. Define $P$ to be the Euclidean orthogonal projection onto the column space, including on rank-deficient outcomes. If $k\ge64B^2 d\log(8d/\delta)$, then with probability at least $1-\delta$ the columns have full rank and $\|P\|_{\infty\to\infty}\le\sqrt{2d}\,B$.
For $k\ge C_B d$ we also have $\E\|P\|_{\infty\to\infty}\ge c_B\sqrt d$ for positive constants depending only on $B$.
\end{prop}
\Needspace{6\baselineskip}
\begin{proof}
We treat the two bounds separately. The lower bound uses an average over all rows.

\paragraph{Upper bound.}
The rows of $\Phi$ are independent and isotropic, with Euclidean norm at most $B\sqrt d$. Apply \cref{lem:gram} with $k$ observations in dimension $d$ and $t=\log(8d/\delta)$. On the resulting event, $V=\Phi^\top\Phi/k$ has smallest eigenvalue at least $1/2$. For each row vector $\phi_i^\top$ we then have
\[
 \sum_j|P_{ij}|\le\sqrt{k}\left(\sum_j P_{ij}^2\right)^{1/2}
 =\sqrt{kP_{ii}}=\sqrt{\phi_i^\top V^{-1}\phi_i}\le\sqrt{2d}\,B.
\]
The first equality uses symmetry and idempotence of $P$.

\paragraph{Lower bound for the unnormalized Gram kernel.}
Let $Q=\Phi\Phi^\top/k$ and write $A(M)=k^{-1}\sum_{i,j}|M_{ij}|$ for the average absolute row sum. For $i\ne j$,
\[
 S=kQ_{ij}=\sum_{\ell=1}^d X_\ell,\qquad X_\ell=\Phi_{i\ell}\Phi_{j\ell}.
\]
The summands are independent, centered and have unit variance. Since $|X_\ell|\le B^2$, their fourth moments are at most $B^4$. Expanding the moments of the sum gives
\[
 \E S^2=d,\qquad
 \E S^4=\sum_\ell\E X_\ell^4+6\sum_{\ell<j'}\E X_\ell^2\,\E X_{j'}^2
 \le dB^4+3d(d-1).
\]
H\"older's inequality gives $\E S^2\le(\E|S|)^{2/3}(\E S^4)^{1/3}$. Thus
\[
 \E|S|\ge\frac{(\E S^2)^{3/2}}{(\E S^4)^{1/2}}
 \ge c'_B\sqrt d,\qquad
 \E A(Q)\ge(1-1/k)c'_B\sqrt d,
\]
where the last step sums over the $k(k-1)$ off-diagonal entries.

\paragraph{Replacing $Q$ by the projection.}
Cauchy--Schwarz over the $k^2$ entries yields
\[
 |A(P)-A(Q)|\le\frac1k\sum_{i,j}|P_{ij}-Q_{ij}|\le\|P-Q\|_F.
\]
Let $s_1,\ldots,s_p$ be the positive singular values of $\Phi/\sqrt k$. On its column space, $P$ has eigenvalue one and $Q$ has eigenvalues $s_j^2$. Both vanish on the orthogonal complement. Consequently
\[
 \|P-Q\|_F^2=\sum_{j=1}^p(1-s_j^2)^2
 \le\|\Phi^\top\Phi/k-I_d\|_F^2.
\]
Each entry of the centered matrix on the right has variance at most $B^4/k$, since it averages $k$ independent products bounded in magnitude by $B^2$. Summing these variances and taking square roots proves
\[
 \E\|P\|_{\infty\to\infty}\ge\E A(P)
 \ge (1-1/k)c'_B\sqrt d-\frac{B^2d}{\sqrt k}.
\]
Choosing $k\ge C_B d$ with $C_B$ sufficiently large gives the desired positive multiple of $\sqrt d$.

\end{proof}
\end{document}